\documentclass[journal]{IEEEtran}
\ifCLASSINFOpdf
\else
\fi
\usepackage{hyperref}

\usepackage{multirow}
\usepackage{orcidlink}
\usepackage{adjustbox}
\usepackage{amssymb}
\usepackage{amsmath}
\usepackage{bbding}
\usepackage{mathtools}
\usepackage{booktabs}
\RequirePackage{fancyhdr}
\RequirePackage{xcolor} 
\RequirePackage{algorithm}
\RequirePackage{algorithmic}
\RequirePackage{eso-pic} 
\RequirePackage{forloop}
\RequirePackage{url}
\RequirePackage{caption}
\usepackage{multirow}
\usepackage{microtype}
\usepackage{newunicodechar}
\newunicodechar{ }{~}
\begin{document}
%
\title{UAV-RVOS: A Benchmark and Representation-Centric Adaptation for Online Aerial Referring Video Object Segmentation}
%
%
%

\author{Kai Ye \orcidlink{0000-0003-0914-0213},
        Guangyue Meng,
        Jianghang Lin \orcidlink{0009-0009-3873-3860},
        Jiayi Ji \orcidlink{0000-0002-9956-6308},
        Pingyang Dai \orcidlink{0000-0001-9780-271X},
        Liujuan Cao \orcidlink{0000-0002-7645-9606}
\thanks{ 
Kai Ye, Guangyue Meng, Jianghang Lin are with the Key Laboratory of Multimedia Trusted Perception
 and Efficient Computing, Ministry of Education of China, and the Institute
 of Artificial Intelligence, Xiamen University, Xiamen 361005, China (e-mail:
 yekai@stu.xmu.edu.cn; hunterjlin007@stu.xmu.edu.cn).

  Jiayi Ji is with the Key Laboratory of Multimedia Trusted Perception and
 Efficient Computing, Ministry of Education of China, Xiamen University,
 Xiamen 361005, China, and also with the National University of Singapore,
 Singapore 119077 (e-mail: jjyxmu@gmail.com).

  Liujuan Cao\textit{(Corresponding author)} and Pingyang Dai are with the Key Laboratory of Multimedia Trusted Perception and Efficient Computing, Ministry of Education
 of China, Xiamen University, Xiamen 361005, China, and also with the
 School of Informatics, Xiamen University, Xiamen 361005, China (e-mail:
 caoliujuan@xmu.edu.cn, pydai@xmu.edu.cn).
 }}

\maketitle

\begin{abstract}
Online Referring Video Object Segmentation (Online RVOS) aims to segment language-specified targets as video frames arrive, using only current and past visual observations. However, existing RVOS benchmarks provide limited coverage of real-world low-altitude UAV videos, where small targets, visually similar instances, and changing aerial viewpoints challenge language-guided segmentation.
To investigate this setting, we introduce UAV-RVOS, a benchmark comprising 671 real-world UAV videos, 1,899 video--text--mask pairs, and 93,178 uniquely annotated sampled frames with human-written referring expressions.
The same domain characteristics that make aerial
RVOS challenging also complicate the adaptation
of pretrained video segmentation models.
In particular, substantial differences from
conventional videos, coupled with limited
domain-specific supervision, call for an effective
and parameter-efficient adaptation strategy.
To address this challenge, we propose AeroFuse,
a representation-centric adaptation framework
built upon frozen SAM3.
Specifically, AeroFuse adapts the language-conditioned
multi-scale visual representations in SAM3's detection
pathway through spatial token-level language
interaction and expression-level, scale-specific
feature modulation, while retaining the pretrained
segmentation and online tracking mechanisms.
With approximately 1.25M additional parameters
in the full video inference model, AeroFuse achieves
the best overall performance among the evaluated
methods on UAV-RVOS while maintaining competitive
results on established RVOS benchmarks.
\end{abstract}

%
\IEEEpeerreviewmaketitle

\section{Introduction}
\begin{figure}[t]
    \centering
    \includegraphics[width=\columnwidth]{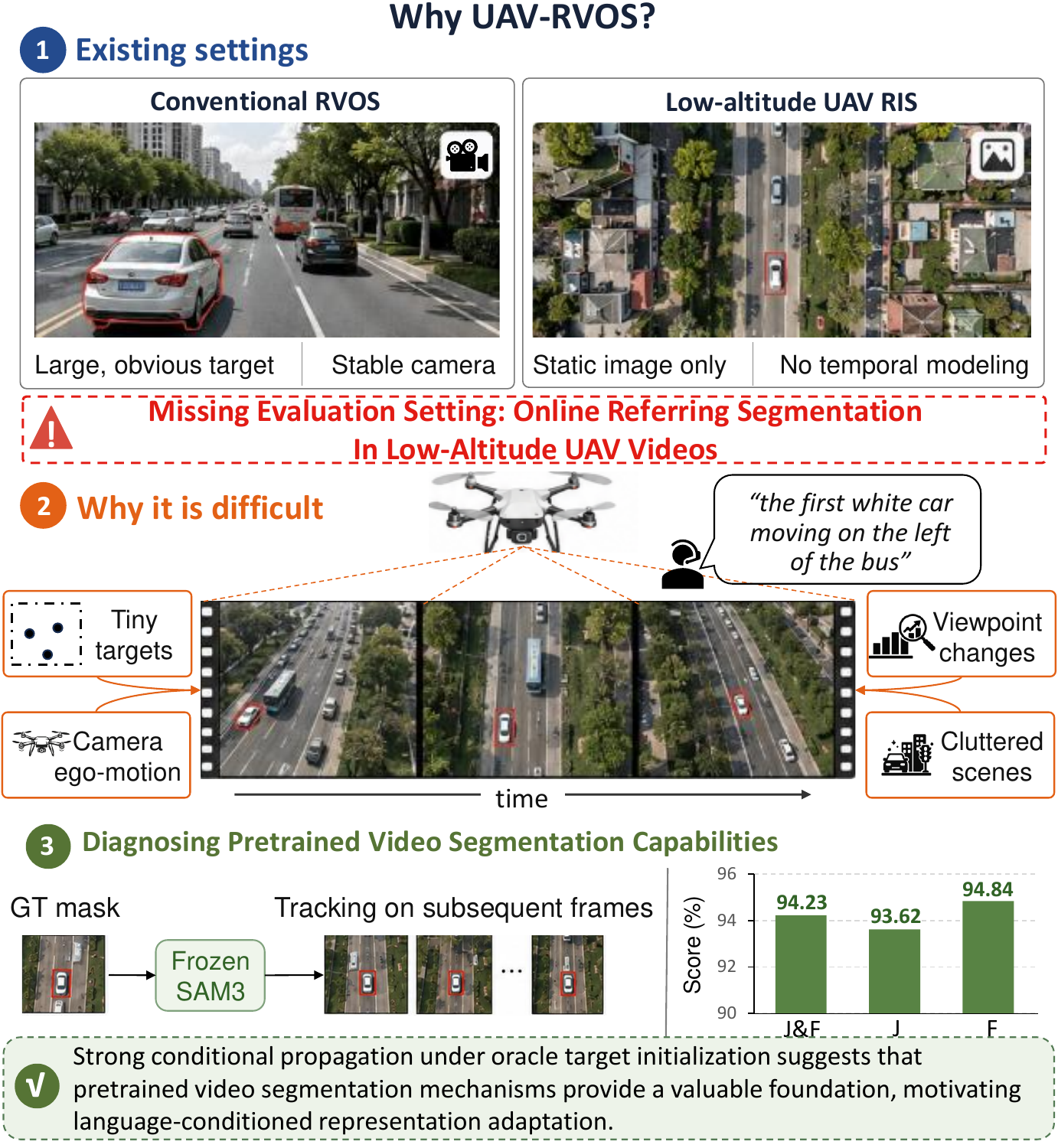}
    \caption{
    Motivation for UAV-RVOS.
    Real-world low-altitude UAV videos present
    challenges including small targets, visually
    similar instances, and changing aerial viewpoints.
    As a complementary diagnostic, frozen SAM3
    achieves 94.23 $\mathcal{J}\&\mathcal{F}$
    on subsequent frames when initialized with
    a ground-truth target mask, illustrating its
    conditional propagation capability.
    }
    \label{fig:motivation}
\end{figure}
\label{sec:introduction}

Referring Video Object Segmentation (RVOS) aims
to identify and segment a target specified by
a natural-language expression throughout a video.
In online RVOS, visual observations arrive
sequentially, requiring models to produce
predictions without accessing future frames.
Recent advances in vision-language learning
and video segmentation have achieved strong
performance on established RVOS benchmarks
~\cite{gavrilyuk2018actor,khoreva2018video,
seo2020urvos,ding2023mevis}.
However, these benchmarks predominantly
contain ground-level or web videos, leaving
real-world low-altitude UAV scenarios
insufficiently represented.
Related studies have explored referring
segmentation in low-altitude UAV images,
such as RIS-LAD
~\cite{ye2025risladbenchmarkmodelreferring},
and in remote-sensing videos, such as
CroBIM-V~\cite{jiang2026crobim}.
Nevertheless, online language-guided
segmentation in low-altitude UAV videos
captured by moving onboard cameras
remains underexplored.

Low-altitude UAV videos pose distinctive
challenges for both language-guided target
identification and temporal association.
Referred objects often occupy a small
fraction of the image, providing limited
appearance details for distinguishing
individual instances.
When multiple objects share similar
categories, colors, or shapes, identifying
the intended target may depend heavily
on spatial relationships and motion cues
expressed in language.
Moreover, movement of the UAV introduces
continuous changes in viewpoint and apparent
target scale, while camera and object motion
alter relative positions and visual appearance.
Consequently, online RVOS requires not only
accurate target segmentation in individual
frames but also consistent association
between the referring expression and its
target as visual observations evolve.
A model may produce plausible masks in
successive frames yet gradually associate
the expression with an incorrect instance.
Figure~\ref{fig:motivation} illustrates
these challenges.

To study this setting, we introduce
\textbf{UAV-RVOS}, a benchmark constructed
from real-world low-altitude UAV videos.
It comprises 671 videos, 1,899
video--text--mask pairs, and 93,178
uniquely annotated sampled frames.
UAV-RVOS provides dense target masks
across sampled frames with consistent
target identities, rather than treating
aerial observations as isolated images.
Its human-written referring expressions
describe appearance, spatial relations,
and motion, enabling language-guided
identification among visually similar
instances.
Multiple referring targets can be
annotated within the same video,
providing distinct segmentation tasks
under shared scene conditions.
We provide a manually curated train--test
split based on scene similarity and adopt
a language-driven evaluation protocol
without ground-truth mask or bounding-box
initialization.
The complete referring expression is
available from the beginning of inference,
while online methods may access only
current and past visual frames.
Together, these designs support the
evaluation of language-guided target
segmentation and temporal identity
consistency in dynamic aerial scenes.

Beyond establishing a dedicated benchmark,
low-altitude UAV videos also present
a challenging setting for adapting strong
pretrained video segmentation models.
Their substantial differences from
conventional videos in target scale,
appearance, and viewpoint create a
pronounced visual domain shift.
At the same time, acquiring dense video
masks and corresponding referring
expressions is labor-intensive, limiting
the amount of UAV-specific supervision
available for model adaptation.
These conditions raise an important
question: how can strong pretrained
video segmentation models be adapted
effectively to the aerial domain
with limited domain-specific supervision?
We approach this problem through
parameter-efficient, representation-centric
adaptation, focusing on strengthening
language-conditioned multi-scale visual
features to better represent referred
targets in low-altitude UAV scenes.

To this end, we propose \textbf{AeroFuse},
a representation-centric adaptation
framework built upon pretrained SAM3.
AeroFuse implements the proposed strategy
in the three-scale visual features of
SAM3's detection pathway through two
complementary language-conditioning
mechanisms.
First, the Text-Driven Simple FPN
(TDS-FPN) constructs multi-scale features
from the frozen visual backbone and
introduces cross-attention between
spatial visual tokens and the full
language-token sequence at each scale.
This enables language information to
condition visual representations at
different spatial positions and resolutions.
Second, Attentional Semantic Pooling (ASP)
uses a learnable summary query to aggregate
the referring expression into a compact
semantic representation.
The resulting expression-level representation
guides independent, scale-specific
Feature-wise Linear Modulation (FiLM),
allowing different visual scales to be
modulated according to the same referring
expression.
By combining spatial token-level
interaction with expression-level
feature modulation, AeroFuse provides
complementary language conditioning
for multi-scale visual representations.
The adapted features enter SAM3's native
detection and segmentation pipeline,
and the predicted masks are subsequently
processed by its online tracker.
Compared with the original SAM3
full-video inference model, AeroFuse
introduces approximately 1.25M
additional parameters.

Our main contributions are summarized
as follows:

\begin{itemize}

\item We introduce \textbf{UAV-RVOS},
a benchmark for online referring video
object segmentation in real-world
low-altitude UAV footage.
It combines temporally consistent
target-mask annotations, human-written
referring expressions, and a
language-driven online evaluation
protocol for studying aerial target
identification and segmentation.

\item We propose \textbf{AeroFuse},
a representation-centric adaptation
framework for pretrained SAM3.
It combines spatial token-level
visual--language interaction with
expression-guided, scale-specific
modulation to adapt multi-scale visual
representations for low-altitude
UAV scenes.

\item We benchmark representative RVOS methods
on UAV-RVOS and systematically analyze
adaptation capacity, model components,
language pooling, and target size.
AeroFuse achieves the best overall
performance on UAV-RVOS while remaining
competitive on established RVOS benchmarks.

\end{itemize}

\section{Related Work}

\textbf{Referring Video Object Segmentation.}
Referring Video Object Segmentation (RVOS) aims to
segment language-specified targets throughout a video.
Early approaches extended image-level referring
segmentation to video sequences or incorporated
spatio-temporal memory for mask propagation
~\cite{bellver2023closer,ye2019cross,oh2019video}.
Transformer-based methods, including
MTTR~\cite{botach2022end} and
ReferFormer~\cite{wu2022language}, further advanced
language-guided segmentation through object queries
and cross-modal interaction, alongside improvements
in temporal modeling
~\cite{ding2022language,li2022you,wu2022multi,
he2024decoupling,luo2023soc}.
For online RVOS, OnlineRefer~\cite{wu2023onlinerefer}
introduced query propagation to associate referred
targets across incoming frames.

More recently, segmentation foundation models have
provided strong pretrained visual representations
and video segmentation capabilities.
SAMWISE~\cite{cuttano2025samwise} adapts
SAM2~\cite{ravi2024sam2} with language and temporal
cues, while SAM3~\cite{carion2025sam} integrates
language grounding, segmentation, and video tracking.
Related studies have also explored vision-language
models and lightweight adaptation for language-guided
segmentation
~\cite{lai2024lisa,yan2024visa,rasheed2024glamm,
jin2024mv,wang2024multimodal}.
Building on these developments, our work focuses
on adapting language-conditioned multi-scale
visual representations in a pretrained video
segmentation model for low-altitude UAV scenes.

\textbf{Referring Segmentation in Remote Sensing Images.}
Referring Remote Sensing Image Segmentation (RRSIS)
aims to identify and segment language-specified
objects in aerial and remote-sensing images.
Existing methods address the characteristics
of overhead imagery through multi-scale cross-modal
interaction, spatial reasoning, and local--global
context modeling
~\cite{liu2024rotated,lei2024exploring,
yuan2024rrsis,ma2025lscf}.
Pretrained vision and segmentation models,
including CLIP~\cite{radford2021learning} and
SAM~\cite{kirillov2023segment}, have also been
explored in remote-sensing referring segmentation
~\cite{chen2025rsrefseg}.

More closely related to low-altitude aerial scenes,
RIS-LAD~\cite{ye2025risladbenchmarkmodelreferring}
introduces a referring image segmentation benchmark
for real-world drone imagery, emphasizing small,
densely distributed objects and diverse viewpoints.
It also explores adaptive semantic reasoning
to improve language-guided target localization.
While these studies address important challenges
in aerial image segmentation, online RVOS additionally
requires target segmentation and identity maintenance
across successive frames without future visual
observations.
Our work investigates this setting through
a low-altitude UAV video benchmark and
representation-centric adaptation of a pretrained
online segmentation model.

\textbf{Benchmark Datasets.}
Existing RVOS benchmarks have progressively expanded
the scope of video-language evaluation.
A2D-Sentences, JHMDB-Sentences, and Ref-DAVIS17
established early evaluation settings
~\cite{gavrilyuk2018actor,khoreva2018video},
while Ref-Youtube-VOS~\cite{seo2020urvos}
introduced larger-scale and more diverse video data.
MeViS~\cite{ding2023mevis} further emphasized
motion-dependent referring expressions and
temporal reasoning.

Beyond conventional videos,
CroBIM-V~\cite{jiang2026crobim} introduces
RS-RVOS Bench for referring video object
segmentation in remote-sensing imagery.
Together with low-altitude referring image
benchmarks such as RIS-LAD, these datasets
extend language-guided segmentation to
aerial and remote-sensing domains.
However, online referring segmentation in real-world
low-altitude UAV videos captured by moving onboard
cameras remains underexplored by existing benchmarks.

\section{The UAV-RVOS Dataset}
\label{sec:dataset}

\begin{table}[t]
    \centering
    \caption{Dataset statistics of UAV-RVOS.}
    \label{tab:dataset_stats}
    \small
    \setlength{\tabcolsep}{7pt}
    \renewcommand{\arraystretch}{1.1}
    \begin{tabular}{@{}lc@{}}
        \toprule
        \textbf{Metric} & \textbf{Value} \\
        \midrule
        Videos & 671 \\
        Train / Test Videos & 603 / 68 \\
        Video--Text--Mask Pairs & 1,899 \\
        Train / Test Pairs & 1,702 / 197 \\
        Unique Annotated Frames & 93,178 \\
        Target--Frame Annotations & 135,473 \\
        Video Resolution & $1920 \times 1080$ \\
        Avg. Annotated Frames / Video & 138.86 \\
        Avg. Pairs / Video & 2.83 \\
        Avg. Words / Expression & 12.75 \\
        Avg. Mask Area Ratio & 0.4996\% \\
        \bottomrule
    \end{tabular}
\end{table}

UAV-RVOS is designed to evaluate two closely
related capabilities in low-altitude UAV videos:
identifying a language-specified target and
maintaining its identity as the camera and
objects move.
Unlike image-based aerial referring benchmarks,
evaluating these capabilities together requires
temporally connected observations and consistent
target annotations across frames.
We therefore combine real-world UAV video
sequences, densely annotated sampled frames,
and human-written referring expressions
within a language-driven online evaluation
protocol.

\textbf{Data Collection.}
All videos were recorded in real-world environments
using a DJI Mavic 3 Pro UAV at altitudes below
100~m, with typical flight speeds of approximately
10--15~m/s.
Recordings were captured at varying camera pitch
angles across more than ten types of environments,
including urban streets, rural roads, bridges,
parking lots, and coastal areas.
Rather than treating aerial observations as
independent images, we preserve continuous
video sequences to capture changes in target
scale, appearance, and relative position
induced by camera and object motion.
This allows models to be evaluated under
the evolving visual conditions encountered
during low-altitude UAV operation.
Visible faces and vehicle license plates
were blurred to protect privacy.

\textbf{Annotation Protocol.}
Frames are sampled from the original video
recordings and annotated with pixel-level
masks for referred targets.
To support evaluation across time, each
referred target is assigned a consistent
identity throughout its trajectory.
We employ a model-assisted annotation workflow
in which SAM3~\cite{carion2025sam} generates
candidate masks that are subsequently inspected
and manually corrected by annotators.
Corrections address inaccurate boundaries,
missing foreground regions, false positives,
and target identity inconsistencies.
The resulting annotations support evaluation
of both frame-level segmentation accuracy
and the correspondence of the referred target
across successive observations.

Referring expressions are manually written
after annotators have viewed the complete video.
Each expression identifies a target through
its appearance, spatial relations, motion,
or combinations of these cues.
This annotation design accommodates cases
where objects cannot be distinguished reliably
by category or appearance alone, particularly
when multiple similar instances are present.
Annotators are therefore instructed to make
the intended target distinguishable from
other instances in the scene.
Because the complete sequence is available
during annotation, expressions may also
refer to motion or events occurring in
later frames.

\textbf{Annotation Quality Control.}
An independent review stage examines mask
boundaries, missing regions, foreground leakage,
and target identity consistency across frames.
Maintaining identity consistency is particularly
important in scenes containing visually similar
instances, where an incorrect association may
otherwise appear as a plausible segmentation.
Referring expressions are also reviewed for
consistency with the video content and their
ability to distinguish the intended target.
Further details of the annotation and review
procedures are provided in the supplementary
material.

\begin{table}[t]
    \centering
    \caption{
    Category distribution in UAV-RVOS.
    ``Pairs'' denotes video--text--mask pairs,
    and ``Annotations'' denotes target--frame
    annotations.
    }
    \label{tab:class_distribution}
    \small
    \setlength{\tabcolsep}{7pt}
    \renewcommand{\arraystretch}{1.1}
    \begin{tabular}{@{}lrr@{}}
        \toprule
        \textbf{Category} & \textbf{Pairs} &
        \textbf{Annotations} \\
        \midrule
        Car        & 1,232 & 87,422 \\
        Motorcycle & 225   & 15,058 \\
        Person     & 163   & 9,952 \\
        Truck      & 149   & 10,822 \\
        Bus        & 89    & 8,498 \\
        Boat       & 25    & 2,552 \\
        Bicycle    & 12    & 806 \\
        Tricycle   & 4     & 363 \\
        \midrule
        Total      & 1,899 & 135,473 \\
        \bottomrule
    \end{tabular}
\end{table}

\textbf{Dataset Statistics and Splits.}
Table~\ref{tab:dataset_stats} summarizes the
dataset composition.
We distinguish four counting units.
A video denotes one recorded UAV sequence.
A video--text--mask pair associates a referred
target trajectory with its expression and
corresponding mask annotations.
A unique annotated frame is counted once per
video, regardless of the number of referred
targets it contains.
A target--frame annotation corresponds to
one target's mask annotation in a sampled frame.
The difference between the two frame-related
counts reflects the presence of multiple
annotated targets in some frames.

The dataset is divided at the video level
into training and test subsets.
We manually curate the split based on scene
similarity to reduce visual redundancy
between the two subsets.
No separate validation split is provided.

The video--text--mask pairs span eight
object categories, as reported in
Table~\ref{tab:class_distribution}.
Cars account for approximately 64.9\% of
the pairs, reflecting the traffic-oriented
composition of the collected footage.
The average target-mask area is only
0.4996\% of the image area, indicating
that many referred targets occupy a small
portion of the visual field.
Together with the presence of multiple
annotated targets in some frames, these
characteristics make UAV-RVOS useful for
examining fine-grained target discrimination
under aerial viewpoints.
We further analyze performance across
different target sizes in the experiments.

\textbf{Evaluation Protocol.}
UAV-RVOS adopts a language-driven protocol
to evaluate target identification and
segmentation without target-specific visual
initialization.
The complete referring expression is provided
before video inference, and models must
identify the specified target without
ground-truth masks, bounding-box prompts,
or other target-specific visual prompts.

For online methods, frames are processed
sequentially, and predictions may depend
only on the current and previously observed
visual frames.
This setting evaluates how models maintain
the language--target correspondence as
the aerial scene evolves.
Offline methods are evaluated under their
respective full-video inference settings,
which may include access to future frames.

Referring expressions may describe motion
or events occurring later in the video.
The online constraint therefore applies
to visual-frame access, while the complete
expression remains available from the
beginning of inference.
When a video contains multiple referring
expressions, each video--text--mask pair
is evaluated independently.

\begin{figure*}[t]
    \centering
    \includegraphics[width=0.9\linewidth]{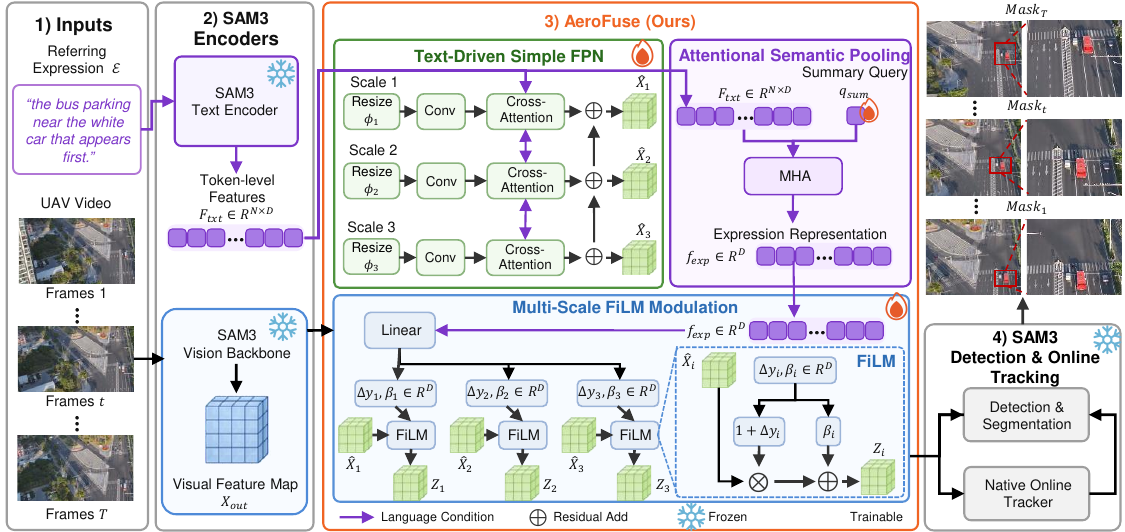}
    \caption{
    Overview of AeroFuse.
    The Text-Driven Simple FPN (TDS-FPN) constructs
    three visual feature scales from the frozen
    SAM3 backbone and introduces spatial token-level
    language interaction at each resolution.
    Attentional Semantic Pooling (ASP) aggregates
    the referring expression into an expression-level
    representation that guides scale-specific
    FiLM modulation.
    The adapted features enter SAM3's native
    detection and segmentation pipeline, whose
    predicted masks are subsequently processed
    by the pretrained memory-based online tracker.
    }
    \label{fig:framework}
\end{figure*}

\section{Method}
\label{sec:method}

\subsection{Framework Overview}
\label{sec:overview}

AeroFuse realizes representation-centric
adaptation by introducing language conditioning
into the multi-scale visual features of SAM3.
The adaptation is implemented in the detection
pathway, where the proposed modules enhance
visual representations before instance-mask
prediction.

As illustrated in Figure~\ref{fig:framework},
the referring expression $\mathcal{E}$
is provided at the beginning of the sequence.
At time step $t$, the model processes
the current frame $I_t$ using only
current and past visual observations.
The frozen SAM3 language encoder extracts
token features
$F_{\mathrm{txt}}\in\mathbb{R}^{N\times D}$,
where $N$ denotes the number of language
tokens and $D$ is the language-conditioning
feature dimension.
Meanwhile, the frozen ViT visual backbone
produces
$X_{\mathrm{out}}^t
\in\mathbb{R}^{C\times H'\times W'}$.
We omit the temporal superscript below
for notational clarity.

AeroFuse introduces two complementary
forms of language conditioning.
First, the Text-Driven Simple FPN (TDS-FPN)
constructs a three-scale visual feature
hierarchy and enables spatial visual tokens
at each resolution to interact with the
full language-token sequence, producing
$\{\hat{X}_i\}_{i=1}^{L}$,
where $L=3$.
Second, Attentional Semantic Pooling (ASP)
aggregates the referring expression into
a compact semantic representation
$f_{\mathrm{exp}}$, which guides independent
Feature-wise Linear Modulation (FiLM)
at each scale.
The resulting adapted features form
\begin{equation}
\mathcal{Z}=\{Z_i\}_{i=1}^{L},
\qquad L=3.
\end{equation}

These features replace the corresponding
visual pyramid features in SAM3's detection
pathway.
The pretrained detection, segmentation,
and memory-based tracking modules retain
their original parameters and inference
procedures.


\subsection{Text-Driven Simple FPN}
\label{sec:simple_fpn}

TDS-FPN combines multi-scale feature
construction with spatially resolved
language conditioning.
The feature hierarchy provides visual
representations at different resolutions,
while cross-modal attention establishes
interactions between spatial visual
tokens and the referring expression
at each scale.
This allows language information to
condition local visual features throughout
the three-scale hierarchy.

Following the simple feature pyramid
design of ViTDet~\cite{li2022exploring},
we construct a three-scale hierarchy
from the final feature map of the frozen
SAM3 ViT backbone:
\begin{equation}
\tilde{X}_i=\phi_i(X_{\mathrm{out}}),
\qquad i=1,\ldots,L,
\end{equation}
where $L=3$ and
$\tilde{X}_i
\in\mathbb{R}^{C_i\times H_i\times W_i}$.
The scale-specific mappings
$\Phi=\{\phi_i\}_{i=1}^{L}$
upsample the backbone feature by factors
of four and two, or preserve its original
spatial resolution.
Upsampling is implemented through cascaded
stride-2 transposed convolutions.
All three pyramid levels are generated
from the same final ViT feature map,
rather than from different backbone depths.

Each pyramid level is further processed by
\begin{equation}
X_i=g_i(\tilde{X}_i),
\end{equation}
where $g_i$ consists of a $1\times1$
convolution for channel alignment,
followed by a $3\times3$ convolution
for local feature refinement.
The resulting feature satisfies
$X_i\in\mathbb{R}^{D\times H_i\times W_i}$.

To introduce language conditioning at
each resolution, we flatten $X_i$ into
spatial visual tokens and use them as
queries in cross-modal attention.
The complete language-token sequence
provides keys and values:
\begin{equation}
\begin{aligned}
Q_i &=
\operatorname{Norm}_v
\bigl(\operatorname{Flat}(X_i)\bigr)+P_i,\\
K &=
\operatorname{Norm}_t
\bigl(\psi_t(F_{\mathrm{txt}})\bigr),\\
V &=
\operatorname{Norm}_t
\bigl(\psi_t(F_{\mathrm{txt}})\bigr).
\end{aligned}
\end{equation}
Here, $\operatorname{Flat}(\cdot)$ converts
the visual feature map into a sequence
of $H_iW_i$ spatial tokens.
$\operatorname{Norm}_v$ and
$\operatorname{Norm}_t$ denote separate
Layer Normalization operations,
$\psi_t$ is a learnable language projection,
and
$P_i\in\mathbb{R}^{H_iW_i\times D}$
denotes a two-dimensional positional encoding.
The corresponding token dimensions are
\begin{equation}
Q_i\in\mathbb{R}^{H_iW_i\times D},
\qquad
K,V\in\mathbb{R}^{N\times D}.
\end{equation}

The cross-modal response at pyramid
level $i$ is computed through
multi-head attention:
\begin{equation}
A_i=
\operatorname{MHA}
\left(
Q_i,K,V;M_{\mathrm{txt}}
\right),
\end{equation}
where
$A_i\in\mathbb{R}^{H_iW_i\times D}$.
Here, $M_{\mathrm{txt}}$ denotes the
language padding mask, which excludes
invalid padding tokens from the attention
operation.
Thus, each spatial visual query attends
only to valid language-token positions.

We incorporate the language response
through a residual projection:
\begin{equation}
\hat{X}_i
=
X_i+
\operatorname{Reshape}
\bigl(\psi_p(A_i)\bigr),
\end{equation}
where
$\psi_p:\mathbb{R}^{D}\rightarrow\mathbb{R}^{D}$
is a learnable linear projection.
Its weights and bias are initialized
to zero, so the cross-modal residual
initially vanishes.

TDS-FPN produces language-conditioned
visual features at three resolutions:
\begin{equation}
\mathcal{F}_{\mathrm{vis}}
=
\{\hat{X}_i\}_{i=1}^{L}.
\end{equation}

In our implementation, the frozen ViT
backbone produces a
$1024\times72\times72$ feature map
from a $1008\times1008$ input image.
TDS-FPN generates three 256-channel
feature levels at spatial resolutions
$288\times288$, $144\times144$,
and $72\times72$, respectively.


\subsection{Attentional Semantic Pooling}
\label{sec:semantic_pooling}

TDS-FPN conditions visual features through
interactions between individual spatial
tokens and the language-token sequence.
However, these spatial interactions do
not explicitly provide a shared semantic
condition for modulating the feature
channels at different scales.
We therefore introduce Attentional Semantic
Pooling (ASP), which aggregates the referring
expression into a compact representation
using a learnable summary query.
This representation provides
expression-level information for subsequent
scale-specific feature modulation.

Given
$F_{\mathrm{txt}}\in\mathbb{R}^{N\times D}$,
ASP employs a learnable summary query
$q_{\mathrm{sum}}\in\mathbb{R}^{1\times D}$
that attends to the language tokens:
\begin{equation}
\bar{f}_{\mathrm{exp}}
=
\operatorname{MHA}
\left(
q_{\mathrm{sum}},
F_{\mathrm{txt}},
F_{\mathrm{txt}};
M_{\mathrm{txt}}
\right),
\end{equation}
where
$\bar{f}_{\mathrm{exp}}
\in\mathbb{R}^{1\times D}$.
The language padding mask
$M_{\mathrm{txt}}$ excludes invalid
language-token positions.

The expression-level representation
is then obtained as
\begin{equation}
f_{\mathrm{exp}}
=
\operatorname{Squeeze}
\left(\bar{f}_{\mathrm{exp}}\right)
\in\mathbb{R}^{D}.
\end{equation}


\subsection{Multi-Scale FiLM Modulation}
\label{sec:film_modulation}

Although ASP provides a shared
expression-level semantic representation,
the three visual feature scales encode
information at different spatial
resolutions.
We therefore employ independent
scale-specific projections to generate
Feature-wise Linear Modulation
(FiLM)~\cite{perez2018film} parameters
from the same expression representation.
This allows language-conditioned channel
modulation to differ across feature levels.

For each language-conditioned feature
$\hat{X}_i
\in\mathbb{R}^{D\times H_i\times W_i}$,
an independent learnable projection
$\psi_m^i:
\mathbb{R}^{D}\rightarrow\mathbb{R}^{2D}$
generates a residual scaling term
$\Delta\gamma_i$ and a shift term
$\beta_i$:
\begin{equation}
[\Delta\gamma_i,\beta_i]
=
\psi_m^i(f_{\mathrm{exp}}),
\qquad i=1,\ldots,L,
\end{equation}
where
$\Delta\gamma_i,\beta_i\in\mathbb{R}^{D}$.

The channel-wise parameters are
broadcast over spatial dimensions
and applied as
\begin{equation}
Z_i
=
\hat{X}_i
\odot(1+\Delta\gamma_i)+\beta_i,
\end{equation}
where $\odot$ denotes element-wise
multiplication.

The weights and biases of each
$\psi_m^i$ are initialized to zero.
Consequently,
$\Delta\gamma_i=\beta_i=0$
at initialization, and FiLM initially
preserves its input feature:
$Z_i=\hat{X}_i$.
During training, the independent
projections learn expression-conditioned
modulation for their respective scales.

The resulting three-scale feature
hierarchy is
\begin{equation}
\mathcal{Z}=\{Z_1,Z_2,Z_3\}.
\end{equation}


\subsection{SAM3 Integration and Online Inference}
\label{sec:sam3_integration}

The adapted features
$\{Z_1,Z_2,Z_3\}$ replace the
corresponding visual pyramid features
in SAM3's detection pathway.
Among them, $Z_3$ serves as the
visual input to SAM3's pretrained
Transformer encoder.
The encoded feature is reshaped into
a spatial feature map and combined
with $Z_1$ and $Z_2$ in the native
pixel decoder.
The resulting features are processed
by SAM3's pretrained object-query
decoder to produce candidate
instance masks.

For online inference, AeroFuse follows
SAM3's native text-prompted detection
and tracking pipeline.
Each video--text--mask pair is
processed independently, with the
tracking state reset at the beginning
of the sequence and the referring
expression supplied at the initial frame.
The detector produces candidate masks,
which are processed by SAM3's existing
confidence filtering, non-maximum
suppression, and temporal association
procedures.
The native online inference procedure
uses only current and past visual
observations.

\begin{table*}[t]
    \centering
    \caption{
    Comparison with representative RVOS methods
    and SAM3-based adaptation baselines.
    Results on established benchmarks for
    existing RVOS methods follow their
    published values.
    }
    \label{tab:main_results}
    \scriptsize
    \setlength{\tabcolsep}{13pt}
    \renewcommand{\arraystretch}{1.15}
    \begin{tabular}{@{}l|ccc|ccc|ccc@{}}
        \toprule
        \multirow{2}{*}{\textbf{Method}}
        & \multicolumn{3}{c|}{\textbf{Ref-Youtube-VOS}}
        & \multicolumn{3}{c|}{\textbf{Ref-DAVIS17}}
        & \multicolumn{3}{c}{\textbf{UAV-RVOS}} \\
        \cmidrule(lr){2-4}
        \cmidrule(lr){5-7}
        \cmidrule(lr){8-10}
        & $\mathcal{J}\&\mathcal{F}$
        & $\mathcal{J}$
        & $\mathcal{F}$
        & $\mathcal{J}\&\mathcal{F}$
        & $\mathcal{J}$
        & $\mathcal{F}$
        & $\mathcal{J}\&\mathcal{F}$
        & $\mathcal{J}$
        & $\mathcal{F}$ \\
        \midrule

        OnlineRefer
        & 63.5 & 61.6 & 65.5
        & 64.8 & 61.6 & 67.7
        & 25.3 & 22.4 & 28.1 \\

        ReferDINO-Swin-T
        & 67.5 & 65.5 & 69.6
        & 66.7 & 62.9 & 70.7
        & 44.6 & 42.8 & 46.3 \\

        ReferDINO-Swin-B
        & 69.3 & 67.0 & 71.5
        & 68.9 & 65.1 & 72.9
        & 47.7 & 46.2 & 49.3 \\

        SAMWISE
        & 69.2 & 67.8 & 70.6
        & 70.6 & 67.4 & 74.5
        & 48.6 & 46.9 & 50.2 \\

        \midrule

        SAM3 (Frozen)
        & 43.0 & 41.9 & 44.1
        & 51.2 & 49.7 & 52.8
        & 49.7 & 46.3 & 53.1 \\

        SAM3-LoRA ($r=16,\alpha=32$)
        & 69.8 & 68.1 & 71.5
        & \textbf{74.2} & \textbf{71.0}
        & \textbf{77.4}
        & 49.6 & 47.0 & 52.2 \\

        SAM3-LoRA ($r=32,\alpha=64$)
        & \textbf{70.6} & \textbf{68.9}
        & \textbf{72.3}
        & 72.0 & 69.2 & 74.7
        & 47.2 & 44.8 & 49.5 \\

        \midrule

        \textbf{AeroFuse}
        & 70.3 & 68.5 & 72.0
        & 73.0 & 70.3 & 75.7
        & \textbf{54.4} & \textbf{51.4}
        & \textbf{57.5} \\

        \bottomrule
    \end{tabular}
\end{table*}


\section{Experiments}
\label{sec:experiments}

\subsection{Experimental Setup}
\label{sec:implementation}

\textbf{Implementation Details.}
We build AeroFuse upon pretrained
SAM3~\cite{carion2025sam}.
The pretrained SAM3 parameters remain
frozen, while TDS-FPN, ASP, and
Multi-Scale FiLM are optimized using
the original SAM3 training objectives.
We employ AdamW with a learning rate
of $1.6\times10^{-4}$ and weight decay
of $0.1$.
Training is conducted on four NVIDIA
RTX 3090 GPUs.

For SAM3-LoRA, we freeze the pretrained
model and optimize the LoRA parameters~\cite{hu2021lora}.
We evaluate ranks
$r\in\{8,16,32,64\}$ with
$\alpha=2r$, using a learning rate of
$8\times10^{-4}$, dropout of $0.03$,
and 20 training epochs.
SAM3-based adaptation methods are
trained independently on the training
split of each benchmark.
Additional training and checkpoint
selection details are provided in
the supplementary material.

\textbf{Evaluation Metrics and Protocol.}
We report region similarity
$\mathcal{J}$, contour accuracy
$\mathcal{F}$, and their average
$\mathcal{J}\&\mathcal{F}$,
which serves as our primary metric.
Unless otherwise specified, all
analyses are conducted on the
UAV-RVOS test set.

For language-guided inference,
the complete referring expression
is available at the beginning of
each sequence.
Online methods use only current
and past visual observations,
whereas offline methods follow
their original full-video inference
settings.
SAM3-based methods employ the
native text-prompted detection
and online tracking procedure,
without ground-truth mask or
bounding-box initialization.


\subsection{Comparison with Existing Methods}
\label{sec:comparisons}

We compare AeroFuse with representative
RVOS methods, including OnlineRefer
~\cite{wu2023onlinerefer},
ReferDINO~\cite{liang2025referdino},
and SAMWISE~\cite{cuttano2025samwise}.
We additionally evaluate frozen SAM3
and SAM3-LoRA to compare different
adaptation strategies within the same
pretrained foundation model.

\textbf{Performance on UAV-RVOS.}
As shown in Table~\ref{tab:main_results},
AeroFuse achieves the best overall
performance on UAV-RVOS, with
54.4 $\mathcal{J}\&\mathcal{F}$,
51.4 $\mathcal{J}$, and
57.5 $\mathcal{F}$.
It ranks first across all three
metrics among the evaluated methods.
Compared with frozen SAM3, the
strongest alternative in overall
$\mathcal{J}\&\mathcal{F}$,
AeroFuse improves the score
by 4.7 points.
The improvements in both region
similarity and contour accuracy
show that the adapted representations
benefit language-guided mask prediction
in low-altitude aerial videos.

The relative performance of existing
methods also differs between UAV-RVOS
and conventional RVOS benchmarks.
For example, frozen SAM3 obtains
43.0 $\mathcal{J}\&\mathcal{F}$
on Ref-Youtube-VOS, below several
dedicated RVOS methods, but reaches
49.7 on UAV-RVOS, where it is the
strongest evaluated baseline.
Meanwhile, methods such as
OnlineRefer and ReferDINO show
different performance rankings
across the benchmarks.
These observations highlight
the value of UAV-RVOS as a
complementary evaluation setting
for language-guided segmentation
in real-world aerial videos.

\textbf{Performance on Established
RVOS Benchmarks.}
AeroFuse achieves 70.3
$\mathcal{J}\&\mathcal{F}$
on Ref-Youtube-VOS and 73.0
on Ref-DAVIS17.
Both results rank second among
the evaluated methods, approaching
the strongest SAM3-LoRA results
of 70.6 and 74.2, respectively.
Together with its performance
on UAV-RVOS, these results show
that language-conditioned
multi-scale representation
adaptation is effective across
the evaluated RVOS settings.


\begin{table}[t]
    \centering
    \caption{
    Adaptation capacity analysis on UAV-RVOS.
    Params denotes additional parameters
    relative to the original SAM3 model.
    }
    \label{tab:adaptation_strategy}
    \scriptsize
    \setlength{\tabcolsep}{11pt}
    \renewcommand{\arraystretch}{1.15}
    \begin{tabular}{@{}lcccc@{}}
        \toprule
        \textbf{Method}
        & \textbf{Params}
        & $\mathcal{J}\&\mathcal{F}$
        & $\mathcal{J}$
        & $\mathcal{F}$ \\
        \midrule

        SAM3 (Frozen)
        & 0
        & 49.71 & 46.30 & 53.12 \\

        LoRA ($r=8$)
        & 0.98M
        & 40.03 & 38.38 & 41.69 \\

        LoRA ($r=16$)
        & 1.96M
        & 49.61 & 47.04 & 52.18 \\

        LoRA ($r=32$)
        & 3.92M
        & 47.16 & 44.77 & 49.55 \\

        LoRA ($r=64$)
        & 7.85M
        & 42.93 & 41.07 & 44.79 \\

        \midrule

        \textbf{AeroFuse}
        & \textbf{$\sim$1.25M}
        & \textbf{54.43}
        & \textbf{51.39}
        & \textbf{57.46} \\

        \bottomrule
    \end{tabular}
\end{table}


\begin{table*}[t]
    \centering
    \caption{
    Performance across target sizes
    on UAV-RVOS.
    Groups are defined by the
    trajectory-wise mean target
    mask-area ratio.
    LoRA denotes the strongest
    evaluated configuration
    ($r=16,\alpha=32$).
    Improvements are measured
    relative to LoRA.
    }
    \label{tab:size_analysis}
    \scriptsize
    \setlength{\tabcolsep}{11pt}
    \renewcommand{\arraystretch}{1.15}
    \begin{tabular}{@{}lcc|cccc|ccc@{}}
        \toprule
        \multirow{2}{*}{\textbf{Group}}
        & \multirow{2}{*}{\textbf{Area Ratio}}
        & \multirow{2}{*}{\textbf{\# Traj.}}
        & \multicolumn{4}{c|}{$\mathcal{J}\&\mathcal{F}$}
        & \multicolumn{3}{c}{\textbf{AeroFuse $-$ LoRA}} \\
        \cmidrule(lr){4-7}
        \cmidrule(lr){8-10}
        & & &
        \textbf{SAM3}
        & \textbf{SAMWISE}
        & \textbf{LoRA}
        & \textbf{Ours}
        & $\boldsymbol{\Delta}_{\mathcal{J}\&\mathcal{F}}$
        & $\boldsymbol{\Delta}_{\mathcal{J}}$
        & $\boldsymbol{\Delta}_{\mathcal{F}}$ \\
        \midrule

        Tiny
        & $<0.10\%$ & 38
        & 37.62 & 42.31 & 39.45
        & \textbf{45.91}
        & +6.46 & +5.68 & +7.23 \\

        Small
        & $[0.10\%,0.30\%)$ & 60
        & 37.61 & \textbf{52.07} & 40.79
        & 46.96
        & +6.17 & +6.13 & +6.21 \\

        Medium
        & $[0.30\%,0.75\%)$ & 51
        & 62.79 & 45.45 & 62.66
        & \textbf{67.43}
        & +4.77 & +4.09 & +5.45 \\

        Large
        & $\geq0.75\%$ & 48
        & \textbf{60.50} & 52.45 & 54.82
        & 56.69
        & +1.87 & +1.36 & +2.38 \\

        \midrule

        Overall
        & -- & 197
        & 49.71 & 48.56 & 49.61
        & \textbf{54.43}
        & +4.82 & +4.35 & +5.28 \\

        \bottomrule
    \end{tabular}
\end{table*}


\begin{table}[t]
    \centering
    \caption{
    Component ablation on UAV-RVOS.
    SFP denotes Simple FPN, and
    MSF denotes Multi-Scale FiLM.
    }
    \label{tab:ablation_components}
    \scriptsize
    \setlength{\tabcolsep}{11pt}
    \renewcommand{\arraystretch}{1.15}
    \begin{tabular}{@{}lccc@{}}
        \toprule
        \textbf{Configuration}
        & $\mathcal{J}\&\mathcal{F}$
        & $\mathcal{J}$
        & $\mathcal{F}$ \\
        \midrule

        TDS-FPN only
        & 47.82 & 45.73 & 49.92 \\

        Visual SFP + Mean + MSF
        & 45.16 & 43.15 & 47.16 \\

        TDS-FPN + Mean + MSF
        & 52.31 & 50.01 & 54.61 \\

        \textbf{TDS-FPN + ASP + MSF}
        & \textbf{54.43}
        & \textbf{51.39}
        & \textbf{57.46} \\

        \bottomrule
    \end{tabular}
\end{table}


\begin{table}[t]
    \centering
    \caption{
    Comparison of language pooling
    strategies on UAV-RVOS.
    The max-pooling variant includes
    LayerNorm and a scaling factor
    of 0.25.
    }
    \label{tab:pooling_strategy}
    \scriptsize
    \setlength{\tabcolsep}{11pt}
    \renewcommand{\arraystretch}{1.15}
    \begin{tabular}{@{}lccc@{}}
        \toprule
        \textbf{Pooling Strategy}
        & $\mathcal{J}\&\mathcal{F}$
        & $\mathcal{J}$
        & $\mathcal{F}$ \\
        \midrule

        Mean Pooling
        & 52.31 & 50.01 & 54.61 \\

        Max Pooling + LN ($\times0.25$)
        & 53.60 & 50.67 & 56.54 \\

        \textbf{ASP}
        & \textbf{54.43}
        & \textbf{51.39}
        & \textbf{57.46} \\

        \bottomrule
    \end{tabular}
\end{table}

\subsection{Analysis of Adaptation Capacity}
\label{sec:adaptation_capacity}

We examine the influence of
adaptation capacity by evaluating
SAM3-LoRA across different ranks
and comparing the results with
AeroFuse on UAV-RVOS.

As shown in
Table~\ref{tab:adaptation_strategy},
LoRA performance varies non-monotonically
with increasing rank.
The $\mathcal{J}\&\mathcal{F}$
score increases from 40.03 at
$r=8$ to 49.61 at $r=16$,
but decreases to 47.16 and
42.93 at ranks 32 and 64.
These results indicate that
increasing adaptation capacity
does not necessarily improve
performance under the available
UAV-specific supervision.

AeroFuse achieves 54.43
$\mathcal{J}\&\mathcal{F}$,
surpassing the strongest evaluated
LoRA configuration by 4.82 points.
AeroFuse introduces approximately
1.25M additional parameters compared
with the original SAM3 full-video
inference model.
This comparison supports the
effectiveness of directing adaptation
toward language-conditioned
multi-scale visual representations,
rather than relying solely on
increased adaptation capacity.

\subsection{Component and Pooling Analysis}
\label{sec:ablation}

\textbf{Component Ablation.}
Table~\ref{tab:ablation_components}
examines the contributions of
spatial token-level language
interaction and expression-level
feature modulation in AeroFuse.
Under the same mean-pooled
FiLM setting, replacing the
visual-only Simple FPN with
TDS-FPN improves
$\mathcal{J}\&\mathcal{F}$
from 45.16 to 52.31,
a gain of 7.15 points.
This comparison shows the
benefit of introducing
spatial language interaction
into the multi-scale
visual feature hierarchy.

The TDS-FPN-only configuration
obtains 47.82
$\mathcal{J}\&\mathcal{F}$,
while combining TDS-FPN
with mean-pooled FiLM
modulation reaches 52.31.
The full model further
improves performance to
54.43 by incorporating ASP.
These results are consistent
with the complementary
contributions of the
two language-conditioning
mechanisms.

\textbf{Language Pooling.}
We further examine how the
expression-level representation
used for Multi-Scale FiLM
is constructed.
Table~\ref{tab:pooling_strategy}
compares mean pooling, the
evaluated max-pooling variant,
and ASP.

ASP achieves 54.43
$\mathcal{J}\&\mathcal{F}$,
improving upon mean pooling
by 2.12 points and the
max-pooling variant by
0.83 points.
The improvement over mean
pooling is also reflected
in contour accuracy
$\mathcal{F}$, which increases
from 54.61 to 57.46.
These results indicate that
learned attention-based
expression aggregation
provides more effective
semantic conditioning for
scale-specific feature
modulation.

\subsection{Analysis across Target Sizes}
\label{sec:size_analysis}

To investigate performance at
different target scales,
we divide the 197 UAV-RVOS
test trajectories into Tiny,
Small, Medium, and Large
groups based on their
trajectory-wise mean target
mask-area ratios.
As shown in
Table~\ref{tab:size_analysis},
AeroFuse improves upon the
strongest evaluated SAM3-LoRA
configuration across all
four size groups.
The gains in
$\mathcal{J}\&\mathcal{F}$
are 6.46, 6.17, 4.77,
and 1.87 points for Tiny,
Small, Medium, and Large
targets, respectively.
The largest improvements
occur in the Tiny and
Small groups, where targets
provide relatively limited
spatial detail.

Among the evaluated methods,
AeroFuse achieves the highest
$\mathcal{J}\&\mathcal{F}$
for Tiny and Medium targets,
reaching 45.91 and 67.43,
respectively.
For Tiny targets, the
improvement over LoRA
includes gains of 5.68
points in region similarity
and 7.23 points in
contour accuracy.

These results indicate that
the benefits of AeroFuse
vary with target scale,
with particularly strong
relative improvements for
smaller referred objects.
This pattern aligns with
its use of spatially resolved
language interaction and
scale-specific visual
feature modulation.

\section{Conclusion}

We introduce UAV-RVOS, a benchmark for online
referring video object segmentation in real-world
low-altitude UAV scenes.
To address substantial visual domain shifts
and limited domain-specific supervision,
we propose AeroFuse, a parameter-efficient,
representation-centric adaptation framework
that combines spatial token-level language
interaction with expression-guided,
scale-specific feature modulation.
Experiments demonstrate that AeroFuse achieves
the best overall performance on UAV-RVOS
among the evaluated methods while remaining
competitive on established RVOS benchmarks.
These results highlight the effectiveness
of targeted language-conditioned representation
adaptation for aerial video segmentation.

\appendices
\subsection{Video Clips and Frame Sequences}

UAV-RVOS contains 671 low-altitude UAV clips stored as temporally ordered JPEG sequences. Within each clip, filenames are consecutively numbered starting at \texttt{00000.jpg}. We verified that the frames listed in the manifests match the stored JPEG files. The manifests list 161,157 frames in total.

We estimated the average frame rate of each stored sequence by dividing its JPEG count by the clip duration indicated in its filename. The resulting estimates range from 23.83 to 24.25 frames per second, corresponding to approximately 24 frames per second for the stored sequences. The annotation arrays use frame indices local to each clip.

\subsection{Annotation and Quality Control}

We used SAM3 to generate candidate masks on sampled frames. Annotators inspected the candidates against the video and manually corrected mask boundaries, filled missing foreground regions, and removed pixels assigned to the target in error. They assigned a consistent identity to each referred instance across its trajectory.

Annotators viewed the complete clip before writing each referring expression. They identified the target through appearance, spatial relations, motion, or a combination of these cues. When several instances shared a category or appearance, the expression could use their relative positions or motion to distinguish the intended target. A video--text--mask pair associates one clip and one referring expression with the corresponding target-mask sequence.

Once the initial masks and expressions were complete, a separate team that had taken no part in the initial annotation reviewed them together. The review covered mask boundaries, missing foreground, leakage into the background or nearby objects, and consistency of the target identity across frames. The reviewers also checked each expression under review against the video and its associated masks to assess whether it identified the intended instance among visually similar objects.

The review team sent its findings to the original annotators, who rechecked the flagged cases against the video and revised the masks, target identities, or expressions as needed.

\subsection{Frame-Aligned Annotation Format and Counts}

For each referred target, the \texttt{segmentations}, \texttt{bboxes}, and \texttt{areas} arrays each contain one entry per clip frame. When the target has a foreground mask, \texttt{segmentations} stores a run-length-encoded (RLE) mask and the other two arrays store its bounding box and area. When the target mask has no foreground, all three entries are set to \texttt{null} at that frame index. The format uses the same \texttt{null} value regardless of why the mask is empty.

For example, in trajectory 689, part of the referred vehicle is still visible along the bottom edge at \texttt{00124.jpg}, and the frame has a nonempty mask. The vehicle is fully out of view at \texttt{00125.jpg}, where the segmentation, bounding box, and area entries are all \texttt{null}.

\begin{table}[t]
  \centering
  \small
  \caption{Dataset counts by unit.}
  \label{tab:supp_dataset_counts}
  \begin{tabular}{@{}p{0.72\columnwidth}r@{}}
    \toprule
    \textbf{Unit} & \textbf{Count} \\
    \midrule
    Video clips & 671 \\
    Video--text--mask pairs & 1,899 \\
    JPEG frames listed in the manifests & 161,157 \\
    Frames with at least one nonempty target mask & 93,178 \\
    Nonempty target--frame masks & 135,473 \\
    \texttt{null} target--frame entries & 328,319 \\
    \bottomrule
  \end{tabular}
\end{table}

The frame count of 93,178 counts a frame once within its clip when at least one target has a nonempty mask. The count of 135,473 counts each nonempty target mask separately, so a frame can contribute multiple masks. The \texttt{null} count likewise uses the target--frame as its unit.

\subsection{Training Configuration and Checkpoint Selection}

We trained AeroFuse and SAM3-LoRA (rank $r=16$, scaling parameter $\alpha=32$) for 20 epochs on UAV-RVOS. Both runs used a fixed training schedule without a validation set. Evaluation used the weights exported after the final epoch. For SAM3-LoRA, the rank-16 updates were merged into the SAM3 weights before evaluation.

The AeroFuse run associated with the reported 54.43 J\&F used additive text fusion. A learned 256-to-256 projection mapped the pooled text representation to the visual feature dimension, and the projected vector was added to the visual features. Section~4 describes multi-scale FiLM. The configuration used to obtain the reported score was the additive configuration described here.

During AeroFuse training, the visual ViT backbone was frozen. The text encoder and its projection, the geometric prompt encoder, the detection Transformer encoder and decoder, the dot-product scoring head, and parts of the feature pyramid were updated alongside the TDS-FPN fusion block, ASP, and the pooled-text projection. The segmentation head and video tracker retained their pretrained weights. SAM3-LoRA kept the SAM3 base weights fixed and trained 1,962,048 low-rank parameters across 149 linear projections in the detection Transformer, box regression head, and prompt MLP of the scoring head.

The two runs used the same Hungarian and one-to-many matching settings. The loss weights were 5 for box L1 regression, 2 for generalized IoU, 20 for classification, and 20 for presence prediction. Both runs trained the detector with the segmentation head disabled and used box, class, and presence supervision.

\subsection{Parameter Counts}

Table~\ref{tab:supp_parameter_counts} reports the trainable parameters of AeroFuse and the inference parameter counts for AeroFuse and the SAM3 reference build used in the main paper. The inference counts cover the detector and tracker. The SAM3 reference build includes the text-pooling projection.

\begin{table}[t]
  \centering
  \small
  \caption{AeroFuse parameter counts.}
  \label{tab:supp_parameter_counts}
  \begin{tabular}{@{}p{0.72\columnwidth}r@{}}
    \toprule
    \textbf{Quantity} & \textbf{Parameters} \\
    \midrule
    AeroFuse trainable parameters & 392,439,861 \\
    AeroFuse video inference model & 859,669,432 \\
    SAM3 reference video inference model & 858,416,056 \\
    Net increase over the SAM3 reference model & 1,253,376 \\
    \bottomrule
  \end{tabular}
\end{table}

AeroFuse adds approximately 1.25 million inference parameters relative to this SAM3 reference build.

\subsection{Inference and Baseline Settings}

AeroFuse, frozen SAM3, and both SAM3-LoRA variants processed all 16,609 frames in the 68 test clips. For each text prompt processed by the inference loop, the tracker propagated forward from frame 0 to the end of the clip and cleared its state before the next prompt. All four configurations used a 15-frame output buffer. Later frames could update tracks while their outputs were still buffered, so the reported results reflect forward tracking with delayed output. Frozen SAM3 and both LoRA variants capped the number of tracked objects at eight. AeroFuse used the uncapped setting.

AeroFuse and both SAM3-LoRA variants used their final-epoch UAV-RVOS weights, with the LoRA updates merged into SAM3 for evaluation. Frozen SAM3 used the original SAM3 checkpoint.

OnlineRefer used a UAV-RVOS checkpoint trained from Swin-L pretrained weights, as recorded in the run commands. It processed one frame at a time and carried its state forward. Both ReferDINO variants used UAV-RVOS checkpoints trained from their corresponding COCO-pretrained weights. They processed the full clip and averaged candidate scores across frames. SAMWISE used a checkpoint fine-tuned on UAV-RVOS from pretrained SAMWISE weights. It processed eight-frame windows, carried memory across windows, and could access later frames within each window.

The AeroFuse and frozen SAM3 scores in Table~3 were computed by rescoring saved predictions after correcting their association with expression IDs. For some repeated text prompts, the corrected mapping reused the same saved prediction for multiple expression IDs.

\subsection{Candidate Matching and Metric Aggregation}

The four SAM3-based configurations saved candidate trajectories and their confidence scores. The evaluator retained candidates with confidence at least 0.5 and matched them to the ground-truth trajectory using Hungarian matching on whole-clip intersection over union (IoU).  For the selected trajectory, the evaluator computed $J$ by dividing the sum of mask intersection areas across the clip by the sum of union areas. When the ground-truth entry was \texttt{null}, any predicted foreground contributed to the union. The evaluator computed $F$ by averaging the frame-level boundary scores over frames with non-null ground-truth masks. It then averaged each metric equally over all 197 expressions and reported the mean of those two averages as $J\&F$.

ReferDINO, SAMWISE, and OnlineRefer used frame-level DAVIS $J$ and $F$. Each method averaged scores over frames within an expression and then averaged equally across expressions. ReferDINO and SAMWISE used the original run-length-encoded ground-truth masks and included frames in which both masks were empty. The SAMWISE scores were recomputed over all 197 expressions. OnlineRefer used single-channel PNG ground-truth masks and skipped frames in which both masks were empty. Thus the UAV-RVOS rows of Table~3 reflect method-specific inference and evaluation settings, including differences in candidate selection, temporal aggregation of $J$, and the treatment of empty frames.

\ifCLASSOPTIONcaptionsoff
  \newpage
\fi

\bibliographystyle{IEEEtran}
\bibliography{references}
 
\end{document}